\documentclass{article}

\usepackage[dblblindworkshop, final]{neurips_2026}
\workshoptitle{SocialAgent: Second Workshop on Large Language Models for Social Reasoning and Simulation}

\usepackage[utf8]{inputenc} %
\usepackage[T1]{fontenc}    %
\usepackage{hyperref}       %
\usepackage{url}            %
\usepackage{booktabs}       %
\usepackage{amsfonts}       %
\usepackage{nicefrac}       %
\usepackage{microtype}      %
\usepackage{xcolor}         %
\usepackage{amsmath}    %
\usepackage{graphicx}   %
\usepackage{multirow}
\usepackage{float}
\usepackage{tabularx}
\usepackage{makecell}
\newcolumntype{Y}{>{\raggedright\arraybackslash}X}

\title{When Can We Trust LLM Personas? Stress-Testing Behavioral Validity Beyond a Single Scenario}

\author{%
  Jiwoo Choi\thanks{These authors contributed equally.} \\
  Dosan International, South Korea \\
  \texttt{choijiwoo@dosan.io}
  \And
  In Ik Lee\footnotemark[1] \\
  Dosan International, South Korea \\
  \texttt{dldlsdlr@dosan.io}
  \And
  Woo Sung Seo\footnotemark[1] \\
  Dosan International, South Korea \\
  \texttt{tjdntjd777@dosan.io}
  \And
  Minho Lee \\
  SolverX, South Korea \\
  \texttt{mhlee@solverx.ai}
  \And
  Yun Young Choi\thanks{Corresponding author.} \\
  SolverX, South Korea \\
  \texttt{young@solverx.ai}
}

\begin{document}

\maketitle

\begin{abstract}
  Large language models (LLMs) are increasingly used to simulate persona-conditioned human behavior. However, whether behavioral fidelity observed in a single scenario transfers to new environments remains underexplored. We study this question in cold-start e-commerce advertising, using real Google Ads outcomes as ground truth for segment-level click behavior. Starting from a persona simulator developed on one product, we freeze its configuration and evaluate it under temporal and product shifts. Under a four-month temporal shift on the same product, the simulator remains relatively robust, achieving an MAE of 31.2---53\% lower than the best tested cold-start non-LLM baseline. In contrast, it fails to transfer reliably across two held-out products, producing errors approximately 16$\times$ and 1.8$\times$ those of their respective best non-LLM baselines. Additional stress tests show that reversing the injected behavioral cue substantially alters population ordering, prompt paraphrases can yield large performance variation, and calibration can fail across LLMs. These results show that strong in-scenario accuracy does not by itself establish behavioral validity, motivating evaluation across held-out scenarios, behavioral-prior interventions, prompts, and models.
\end{abstract}

\section{Introduction}

A central challenge in LLM-based social simulation is not simply whether a model can reproduce observed human behavior, but whether such agreement provides evidence of behavioral validity beyond the evaluated setting. Such simulations offer an attractive alternative when direct human data collection is costly or unavailable, and have been explored as proxies for individuals, demographic groups, and broader populations \citep{argyle2023out,aher2023using,hu2024quantifying}. However, evidence that behavioral fidelity observed in one setting transfers beyond that setting remains limited. An accurate match in a single scenario can admit multiple explanations: the simulator may capture behavioral regularities that transfer across settings, or its persona, prompt, and contextual assumptions may simply align with the structure of that particular scenario. This concern is particularly important given evidence that simulated behavior can vary substantially with persona construction, prompt formulation, response design, and model choice \citep{santurkar2023whose,bisbee2024synthetic,tjuatja2024llms,dominguezolmedo2024questioning,lutz2025prompt}. This motivates us to examine whether behavioral fidelity observed in a single scenario persists under changes in time, product context, prompting, and model choice.

We study this problem in cold-start e-commerce advertising, where persona simulations can be evaluated against real exposure-level behavioral outcomes rather than self-reported preferences. Advertising clicks provide a challenging setting because they are low-base-rate behaviors shaped not only by product interest, but also by attention, exposure, and contextual factors. Conventional CTR prediction methods typically rely on historical interaction logs \citep{perlich2014targeted,geng2024breaking,cui2026field,liu2025realtime}, whereas persona simulation offers a potential alternative for new campaigns without such data. One recent study found that a minimal demographic persona combined with a relative qualitative banner-blindness cue achieved strong in-campaign calibration \citep{choi2026whatmatters}. However, a single-campaign evaluation could not determine whether this performance reflected a transferable property of the simulator or scenario-specific alignment with the observed behavioral structure.

To examine this distinction, we freeze the previously selected simulator and evaluate it without scenario-specific retuning under a four-month temporal shift and two held-out product shifts. Our experiments reveal a clear asymmetry in transfer. The simulator remains comparatively stable over time on the original product, yet its calibration deteriorates substantially when transferred to new products. Further analyses suggest that these failures arise from multiple sources: simulated behavior is sensitive both to the structural assumptions encoded in behavioral cues and to semantic relationships between personas, products, and ad context. Prompt and model variations introduce additional instability, suggesting that persona fidelity depends on the interaction between the simulator and its evaluation environment.

These results shift the focus from identifying a single high-performing prompt configuration to establishing when an LLM persona simulator can be treated as a valid behavioral proxy. This distinction is particularly important for social simulation, where agreement in one environment may reflect scenario-specific structure rather than transferable behavioral fidelity \citep{bisbee2024synthetic,lin2026psychological,samuel2025personagym}. We make four contributions:

\begin{itemize}
\item We introduce a frozen, real-world validation protocol for LLM persona simulation using observed advertising behavior, covering one temporal held-out setting and two product held-out settings without scenario-specific retuning.
\item We identify a clear dissociation between temporal and product transfer: the simulator remains comparatively stable over time within the same product but degrades substantially under product and semantic-context shifts.
\item Through reverse-cue interventions, persona-level analysis, reasoning traces, prompt paraphrases, and cross-model evaluation, we characterize two complementary failure modes: sensitivity to structural behavioral priors and persona--product relevance gating.
\item We propose an evaluation protocol combining held-out scenarios, behavioral-prior interventions, prompt robustness tests, and multiple simulator models before single-scenario accuracy is interpreted as evidence of behavioral validity.
\end{itemize}

\section{Related work}

\subsection{LLMs as simulators of human and population behavior}

LLMs have increasingly been studied as proxies for human individuals and populations. Demographically conditioned language models can reproduce aspects of survey responses and experimental behavior \citep{argyle2023out,aher2023using}, while generative-agent frameworks extend this idea to interactive settings \citep{park2023generative}. Subsequent work shows that persona conditioning can induce meaningful behavioral differentiation, but that fidelity varies across groups, tasks, and persona specifications \citep{hu2024quantifying,santurkar2023whose}. We build on this literature by asking whether persona-level fidelity persists when the simulator is fixed and the evaluation environment changes.

\subsection{Validity and robustness of persona simulation}

Recent studies caution against treating synthetic responses as interchangeable with human data. Aggregate agreement can mask discrepancies in underlying behavioral relationships \citep{bisbee2024synthetic}, while response format, answer ordering, persona formulation, and semantically similar prompts can substantially alter simulated outcomes \citep{tjuatja2024llms,dominguezolmedo2024questioning,lutz2025prompt}. Persona-focused benchmarks and methodological work therefore emphasize explicit validation against human behavior and robustness to implementation choices \citep{samuel2025personagym,lin2026psychological,ziems2024can}. We extend this concern to cross-scenario validity through frozen temporal and product held-out evaluations together with prompt, behavioral-prior, and model stress tests.

\subsection{LLMs for advertising and behavioral prediction}

Conventional advertising response models estimate click-through rate from historical user--ad interactions \citep{perlich2014targeted}, while recent work incorporates LLMs through textual behavior modeling, semantic feature extraction, advertising retrieval, and personalized shopping simulation \citep{geng2024breaking,cui2026field,liu2025realtime,wang2025customerr1}. These approaches generally assume access to behavioral logs and focus on prediction or retrieval performance. In contrast, we study cold-start campaigns without target-campaign histories and use real advertising outcomes as a testbed for evaluating the behavioral validity of repeated persona simulations.
\section{Methodology}

\subsection{Task and persona simulation}

We study cold-start e-commerce display advertising, where historical interaction logs for a target campaign are unavailable or insufficient. For persona segment $s$ on day $t$, the LLM simulator produces repeated binary click decisions conditioned on the persona $p_s$, advertisement $a$, and behavioral context $d$. Predicted CTR and clicks are computed as

\begin{gather}
\hat{y}_{s,t,i} = f_{\theta}(p_s,a,d),
\qquad
\widehat{\mathrm{CTR}}_{s,t}
= \frac{1}{N_{s,t}}
\sum_{i=1}^{N_{s,t}}\hat{y}_{s,t,i},
\\
\hat{C}_{s,t}
= I_{s,t}\widehat{\mathrm{CTR}}_{s,t}.
\end{gather}

where $\hat{y}_{s,t,i}\in\{0,1\}$, $N_{s,t}$ is the number of simulated impressions, and $I_{s,t}$ is the observed number of impressions. In all reported experiments, we set $N_{s,t}=I_{s,t}$, generating one binary LLM decision for each observed impression.

Each audience segment is defined by age range, gender, parental status, income range, and a shared shopping-interest attribute. The five segments are denoted A--E: A is a 45--54-year-old female parent, B a 55--64-year-old male parent, C a 25--34-year-old female non-parent, D a 25--34-year-old male non-parent, and E a 35--44-year-old female parent. All segments share the same shopping-interest setting.

\subsection{Development configuration}

We begin with a persona-simulation configuration previously selected in a single-campaign study \citep{choi2026whatmatters}. The study compared alternative persona descriptions, behavioral signals, and prompt formulations, and selected a configuration based on a minimal demographic persona and a relative qualitative banner-blindness cue. The development campaign, referred to as Product-01, advertises a jelly product and covers a seven-day period from April 5 to April 11, 2026.

The selected behavioral cue is:

\begin{quote}
Younger adults tend to show much stronger banner blindness than older adults.
\end{quote}

The simulator does not receive an explicit CTR prior, an absolute banner-blindness rate, or a segment-specific numerical target. Each advertisement is represented using its image and associated textual metadata, and the model returns a binary click decision for each simulated impression.

In the present study, this Product-01 period is treated exclusively as the development scenario. The selected configuration is fixed before evaluating any of the held-out campaign outcomes described below.

\subsection{Frozen evaluation protocol}

Our central methodological design is to separate configuration development from subsequent validation. After selecting the Product-01 configuration, we keep the persona definition, prompt template, behavioral cue, model settings, and simulation procedure fixed for the main held-out evaluations. No scenario-specific prompt selection or retuning is performed.

We consider three held-out settings. First, Product-01 August evaluates the same product from August 12 to August 18, approximately four months after the development period. The persona definitions, prompt, behavioral cue, advertisement image and text, model version, temperature, and simulation procedure are identical to those used in April; only the evaluation period and observed campaign outcomes change. We therefore treat this setting as a \textit{temporal held-out evaluation}. For comparison, we introduce a persistence baseline that applies each persona's aggregate April CTR to its daily August impressions. Predicted clicks are rounded to the nearest integer.

Second, to evaluate transfer across product contexts, we use two held-out products that differ from Product-01 in product category and in the potential relevance of persona attributes to the advertised product. The two held-out campaigns were selected based on data availability, prior to examining simulation outcomes. Product-02 is a baby-food product, making parental status potentially relevant to product interest, whereas Product-03 is a popcorn product from a different consumer category. The ad assets are product-specific, while the ad-input representation and simulation procedure remain unchanged across products. Each evaluation setting spans seven days, with campaign sizes ranging from approximately 0.75 to 1.19 million impressions; detailed campaign statistics are reported in Appendix~\ref{app:scenario_stats}.

\subsection{Stress tests}

Beyond the main held-out evaluations, we conduct three stress tests that vary one component of the simulation at a time while keeping the remaining configuration fixed.

\paragraph{Behavioral-prior intervention.}
We reverse the age-related banner-blindness cue from younger adults exhibiting stronger banner blindness to older adults exhibiting stronger banner blindness. This intervention tests how strongly the simulated population ordering depends on the structural assumption encoded in the behavioral prior.

\paragraph{Prompt paraphrase sensitivity.}
We evaluate six semantically similar formulations of the same directional banner-blindness cue, varying wording, modality, and statement strength while holding all other inputs fixed. We test these variants on Product-01 and Product-03. We additionally evaluate two independently LLM-generated paraphrases and one back-translated variant on Product-01. The complete formulations and generation procedures are reported in Appendix~\ref{app:prompt_variants}.

\paragraph{Cross-model evaluation.}
We repeat the simulation with Gemini while preserving the persona information, behavioral cue, advertisement inputs, and binary click-decision task, thereby testing whether calibration behavior depends on the simulator model. Model settings are reported in Appendix~\ref{app:model_settings}.

\paragraph{Post-hoc diagnostic.}
After observing the Product-03 failure, we additionally remove travel-related terms from its advertisement caption to diagnose contextual sensitivity. Because this intervention was designed after inspecting the held-out results, we treat it strictly as a post-hoc diagnostic rather than part of the frozen generalization evaluation.

\subsection{Evaluation metrics}

We evaluate predicted clicks over persona--day instances using mean absolute error (MAE), mean absolute percentage error (MAPE), and root mean squared error (RMSE), computed between observed and simulated click counts. MAPE is computed directly over persona--day instances; no evaluated instance has zero observed clicks. We additionally compare observed and predicted persona-level CTR to distinguish absolute calibration from relative population structure, reporting Spearman rank correlation across the five personas.

\section{Experimental results}

\begin{figure*}[t]
    \centering
    \includegraphics[width=0.85\textwidth]{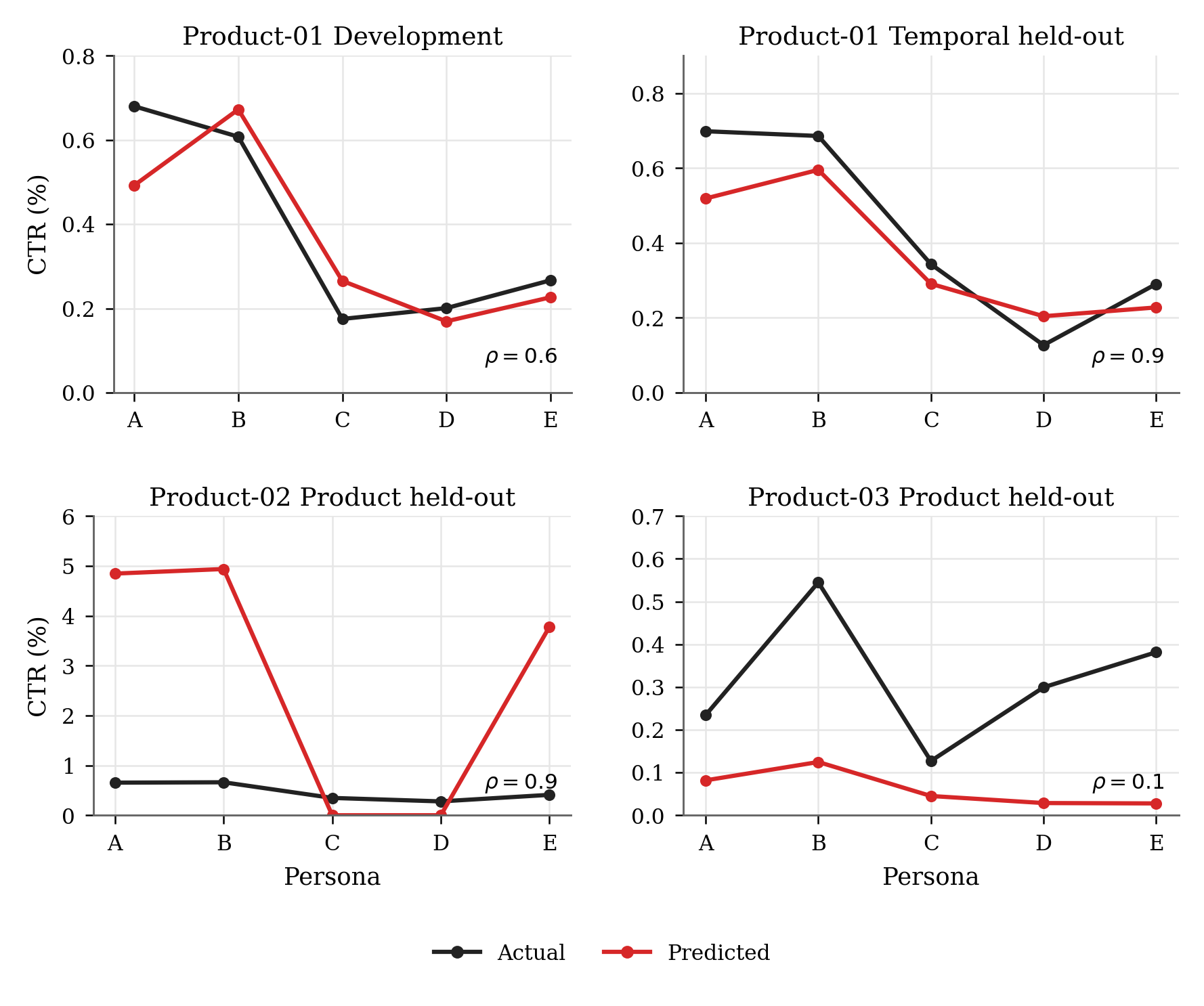}
    \caption{Persona-level observed and simulated CTR across the development and held-out scenarios. Each panel aggregates outcomes over the corresponding seven-day period for the five personas. The y-axis range differs across panels to preserve within-scenario calibration patterns. The same-product temporal evaluation retains relatively similar population structure, whereas the product held-out settings exhibit distinct forms of calibration failure.}
    \label{fig:persona_calibration}
\end{figure*}

Table~\ref{tab:main_results} summarizes aggregate performance across the development and held-out scenarios, while Figure~\ref{fig:persona_calibration} compares observed and simulated CTR at the persona level. Together, they show that performance remains comparatively stable under the same-product temporal shift, but does not transfer uniformly across evaluation settings.

\begin{table*}[h]
\caption{Aggregate click-estimation performance across development and held-out scenarios.
Lower values are better. Bold indicates the best result within each scenario.
The persistence baseline uses observed April persona-level CTRs and is not a cold-start baseline.
Complete results for all non-LLM baselines are reported in Appendix~\ref{app:full_baselines}.}
\label{tab:main_results}
\centering
\small
\begin{tabular}{llrrr}

\toprule
Scenario & Method & MAE $\downarrow$ & MAPE (\%) $\downarrow$ & RMSE $\downarrow$ \\
\midrule

\multirow{3}{*}{\shortstack[l]{Product-01\\Development}}
& Rule-based (avg) & 54.5 & 81.7 & 63.8 \\
& Direct Prior (0.2\%) & 51.1 & 37.1 & 73.0 \\
& Ours & \textbf{24.1} & \textbf{25.8} & \textbf{29.8} \\
\midrule

\multirow{4}{*}{\shortstack[l]{Product-01\\Temporal held-out}}
& Rule-based (avg) & 65.8 & 78.0 & 98.1 \\
& Direct Prior (0.2\%) & 73.5 & 54.4 & 87.0 \\
& Persistence (April CTR) & \textbf{25.2} & \textbf{25.9} & \textbf{32.2} \\
& Ours & 31.2 & 27.9 & 36.8 \\
\midrule

\multirow{3}{*}{\shortstack[l]{Product-02\\Product held-out}}
& Rule-based (avg) & \textbf{25.1} & \textbf{30.2} & \textbf{33.5} \\
& Direct Prior (0.2\%) & 48.0 & 52.1 & 51.5 \\
& Ours & 401.5 & 461.0 & 479.4 \\
\midrule

\multirow{3}{*}{\shortstack[l]{Product-03\\Product held-out}}
& Rule-based (avg) & 62.9 & 113.3 & 70.7 \\
& Direct Prior (0.2\%) & \textbf{33.5} & \textbf{43.5} & \textbf{39.0} \\
& Ours & 60.9 & 77.8 & 68.5 \\
\bottomrule
\end{tabular}
\end{table*}

\subsection{Development-scenario performance}

We first report the Product-01 development scenario as a reference point for the subsequent held-out evaluations. On this seven-day campaign, the selected persona simulator achieves an MAE of 24.1, a MAPE of 25.8\%, and an RMSE of 29.8. As shown in Table~\ref{tab:main_results}, this is substantially lower than both representative non-LLM baselines: the Direct Prior (0.2\%) obtains an MAE of 51.1, while the rule-based baseline obtains an MAE of 54.5. The corresponding persona-level results in Figure~\ref{fig:persona_calibration}(a) also show that the simulated CTRs capture the broad differences in response propensity across the five audience segments.

Because the simulator configuration was selected using this campaign, however, we treat these results only as development-scenario performance. They establish that the configuration can reproduce the observed behavior within its development setting, but do not by themselves indicate whether the same behavioral fidelity persists when the evaluation environment changes.

\subsection{Temporal held-out evaluation}

We evaluate the frozen simulator on Product-01 during August 12--18, approximately four months after the development period. The product, advertisement creative, persona definitions, behavioral cue, prompt, and simulator settings remain unchanged; only the evaluation period and observed outcomes differ. The simulator achieves an MAE of 31.2, a MAPE of 27.9\%, and an RMSE of 36.8. 
The simulator's MAE is approximately 53\% lower than the rule-based baseline (65.8) and lower than the Direct Prior (0.2\%) baseline (73.5). The persistence baseline achieves an MAE of 25.2, with lower MAPE and RMSE.

Figure~\ref{fig:persona_calibration}(b) shows that the relative ordering of the five personas also remains broadly aligned with the observed outcomes. The simulator achieves a persona-level Spearman correlation of 0.9, compared with 0.7 for the persistence baseline. We therefore interpret this result as evidence of comparatively stable calibration under a same-product temporal shift, rather than precise tracking of persona-specific temporal changes.

\subsection{Product held-out evaluation}

We then test cross-product transfer on Product-02 and Product-03 without product-specific retuning. In contrast to the temporal evaluation, the simulator does not retain its Product-01 advantage.

On Product-02, the simulator obtains an MAE of 401.5, compared with 25.1 for the rule-based baseline and 48.0 for the Direct Prior (0.2\%), making its error approximately 16 times larger than the best baseline. On Product-03, its MAE is 60.9, compared with 33.5 for the Direct Prior (0.2\%), an increase of approximately 82\%.

These results reveal a clear asymmetry in transfer: performance remains comparatively stable across time within the original product, but degrades substantially when the product context changes. Temporal robustness within one product therefore does not establish cross-product behavioral validity.

\subsection{Persona-level calibration across scenarios}

Figure~\ref{fig:persona_calibration} reveals that similar aggregate errors can arise from different persona-level failure patterns. For Product-01, observed and predicted persona ordering remains broadly aligned in both April and August, with Spearman correlations of $\rho=0.6$ and $\rho=0.9$, respectively. This indicates stable relative population structure, although not precise tracking of temporal changes for individual personas.

Product-02 shows severe scale miscalibration despite preserving the relative ordering ($\rho=0.9$). Personas A and B are correctly ranked among the highest-response groups, but their predicted CTRs approach 5\%, far above observed rates below 0.7\%, while C and D are predicted near zero.

Product-03 exhibits a different failure mode: the simulator underpredicts CTR across all personas and largely fails to recover the observed ordering ($\rho=0.1$). Thus, Product-02 preserves population structure but fails in absolute calibration, whereas Product-03 fails in both.

These results show that population ordering alone is insufficient evidence of behavioral validity and motivate the failure analyses in the next section.

\section{Ablation and failure analysis}

The held-out results show that behavioral fidelity depends strongly on the evaluation context. We next examine three sources of this instability: the injected behavioral prior, prompt and model choice, and semantic interactions between personas and advertisements.

\subsection{Sensitivity to behavioral priors}

We first intervene on the behavioral prior while holding the remaining simulation configuration fixed. The frozen simulator uses the cue ``Younger adults tend to show much stronger banner blindness than older adults.'' In the reverse-cue condition, we invert only this directional relationship to state that ``Older adults tend to show much stronger banner blindness than younger adults,'' leaving the persona definitions, advertisement input, model, and generation settings unchanged. Under the original cue, the predicted population ordering broadly follows the observed Product-01 structure. Reversing the cue substantially changes this ordering: the predicted ranking shifts toward the younger personas, yielding a Spearman correlation of approximately $\rho=-0.9$ with the observed CTR ordering.

\begin{figure}[t]
    \centering
    \includegraphics[width=0.82\linewidth]{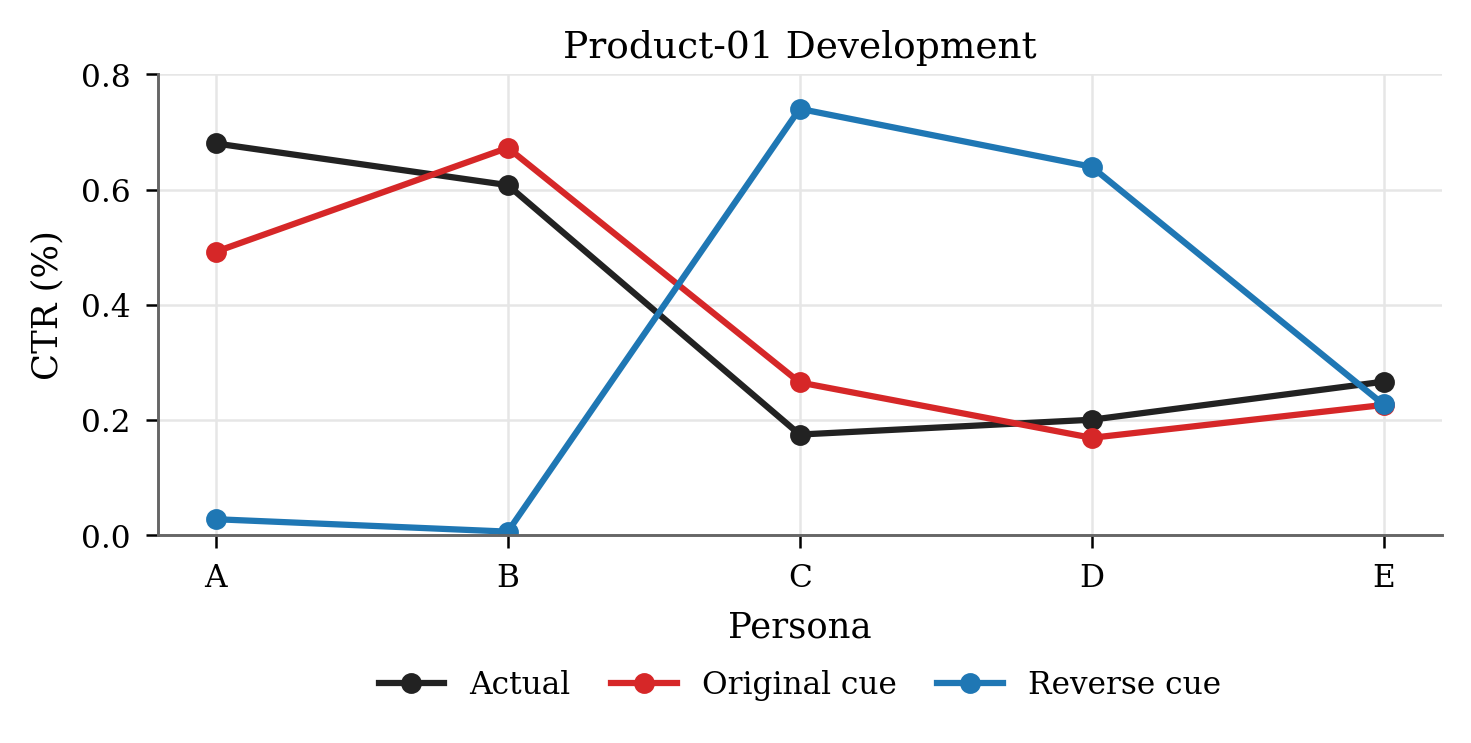}
    \caption{Effect of reversing the age-related banner-blindness cue on Product-01 persona-level CTR. Reversing the behavioral prior substantially changes the simulated population ordering, showing that relative persona behavior is sensitive to structural assumptions encoded in the prompt.}
    \label{fig:reverse_cue}
\end{figure}

Figure~\ref{fig:reverse_cue} illustrates this shift. The result indicates that the injected behavioral prior acts as a strong structural constraint on simulated population behavior. However, the Product-02 results in Section~4 show that recovering relative ordering alone is not sufficient for calibration; structural alignment and absolute behavioral propensity are distinct requirements.

\subsection{Prompt and model sensitivity}

Table~\ref{tab:prompt_sensitivity} shows that preserving the semantic direction
of the behavioral prior does not guarantee stable calibration. Across six
paraphrases on Product-01, MAE ranges from 24.1 to 82.5, with no monotonic
relationship between apparent statement strength and performance. For
Product-03, all six variants remain strongly under-calibrated: predicted
aggregate CTR ranges from 0.010\% to 0.075\%, compared with an observed
0.288\%. Prompt wording can therefore alter calibration, but rephrasing alone
does not recover validity after the product shift. Two independently LLM-generated paraphrases (Variants 7 and 8) yield MAEs of 39.6 and 68.1 on Product-01. A back-translated variant (Variant 9) yields an MAE of 89.4 but changes the original cue's meaning (Appendix~\ref{app:prompt_variants}).

Model substitution produces a more extreme calibration shift. As shown in Table~\ref{tab:cross_model}, GPT-5-nano predicts an aggregate Product-01 CTR of 0.354\%, close to the observed 0.367\%, whereas Gemini 2.5 Flash-Lite predicts 87.10\%, with persona-level predictions ranging from 79.11\% to 97.18\%. This indicates a substantial calibration shift under the tested model substitution. Both runs use the same prompt text and binary click aggregation, while structured-output APIs, reasoning settings, and image delivery differ (Appendix~\ref{app:model_settings}). We therefore interpret the result as a robustness test of the simulation procedure rather than as a general comparison of model quality.

\begin{table}[t]
\caption{Sensitivity to behavioral-cue phrasing.
All variants preserve the same directional prior.
Full cue formulations are provided in
Appendix~\ref{app:prompt_variants}.
The observed Product-03 CTR is 0.288\%.}
\label{tab:prompt_sensitivity}
\centering
\small
\begin{tabular}{crrrr}
\toprule
& \multicolumn{3}{c}{Product-01 Dev.}
& Product-03 \\
Variant & MAE & MAPE (\%) & RMSE
& Pred. CTR (\%) \\
\midrule
1 & 82.5 & 72.5 & 103.2 & 0.010 \\
2 & 38.0 & 37.5 & 49.8 & 0.053 \\
3 (Frozen) & \textbf{24.1} & \textbf{25.8}
& \textbf{29.8} & 0.054 \\
4 & 70.3 & 70.9 & 79.0 & 0.018 \\
5 & 30.7 & 28.6 & 38.6 & 0.075 \\
6 & 32.3 & 36.9 & 35.1 & 0.054 \\
\bottomrule
\end{tabular}
\end{table}

\begin{table}[t]
\caption{Cross-model calibration on Product-01 Development. CTR values are percentages. Both simulators receive the same persona information, behavioral cue, advertisement input, and binary click-decision task.}
\label{tab:cross_model}
\centering
\small
\begin{tabular}{lrrr}
\toprule
Persona
& Observed
& \shortstack{GPT-5-nano\\Predicted}
& \shortstack{Gemini\\Predicted} \\
\midrule
A & 0.680 & 0.492 & 93.47 \\
B & 0.608 & 0.672 & 80.39 \\
C & 0.175 & 0.265 & 90.85 \\
D & 0.201 & 0.169 & 79.11 \\
E & 0.267 & 0.226 & 97.18 \\

\midrule
Overall & 0.367 & 0.354 & 87.10 \\
\bottomrule
\end{tabular}
\end{table}

\subsection{Failure mechanisms under product shift}

The two product shifts reveal different semantic failure modes. For
Product-02, the baby-food context makes parental status highly salient:
non-parent personas C and D are predicted near zero, while parent personas
A, B, and E are strongly overpredicted. Generated rationales repeatedly use
non-parent status as a reason not to click, suggesting that persona--product
relevance can act as an overly strong gating signal. Notably, this setting
still preserves the observed persona ordering ($\rho=0.9$), showing that
relative structure can remain plausible while absolute calibration fails.

Product-03 instead shows broad underprediction and weak ordering
($\rho=0.1$). Generated rationales repeatedly invoke travel-related caption
terms when judging personal relevance. In a post-hoc diagnostic, removing
these terms reduces MAE from 60.9 to 35.5, although it remains slightly worse
than the Direct Prior baseline (33.5). Because the intervention was designed
after observing the failure, we treat it only as diagnostic evidence. Together,
the two cases show that persona fidelity depends on interactions between the
behavioral prior and the semantic relationship between persona and context.

\section{Discussion and limitations}

Our results suggest that behavioral validity in LLM persona simulation is
conditional rather than intrinsic. A simulator that performs well in one
scenario may remain stable along one generalization axis while failing along
another. In our setting, the frozen simulator transfers comparatively well
across time when the product and advertising context remain fixed, yet loses
this advantage under product shifts. Consequently, strong in-scenario accuracy
or same-context temporal robustness should not be interpreted as evidence that
an LLM persona represents a generally valid behavioral population model. The persistence baseline further shows that same-product temporal stability does not necessarily imply predictive gains over historical CTR information.

The failure analyses further show why aggregate performance alone provides an
incomplete picture. The behavioral prior strongly influences relative persona
ordering, while semantically similar prompt realizations can produce
substantially different calibration. The cross-model stress test shows a substantial change in the scale of simulated click propensity. Product context introduces an
additional interaction: Product-02 preserves plausible relative ordering while
severely misestimating absolute response, whereas Product-03 fails in both
scale and ordering. These results suggest that simulated behavior emerges from
the interaction among persona attributes, behavioral priors, prompt
realization, model-specific tendencies, and contextual semantics. Treating the
``persona'' as a stable behavioral entity independently of these components
can therefore obscure important sources of variation.

This distinction has implications for evaluating LLM-based social and
behavioral simulation more broadly. Validation should separate relative
population structure from absolute behavioral calibration and should test
multiple axes of shift with the simulator configuration fixed in advance.
Simple non-LLM references are also important: in our product held-out settings,
basic rule-based or direct-prior baselines outperform the LLM simulator despite
its strong development and temporal performance. A useful evaluation protocol
should therefore ask not only whether simulated groups differ in plausible
ways, but whether those differences remain quantitatively calibrated under
changes in time, context, prompt realization, and model choice.

Our study has several limitations. We evaluate one previously selected simulator configuration, two held-out products, and five demographic personas in a single advertising setting, so the observed failure modes should not be assumed to characterize other configurations, product categories, behavioral domains, or population definitions.
The temporal evaluation covers one later campaign
period, and the robustness analyses examine a limited set of prompt
paraphrases, one directional cue intervention, and one alternative LLM. 
The cross-model experiment is a portability stress test rather than a controlled comparison of optimally tuned models, as differences in API configurations and inference settings limit attribution to model choice alone. In addition, the Product-03 caption
intervention is explicitly post-hoc, and model-generated rationales are used
only to formulate diagnostic hypotheses rather than as causal evidence.
Broader multi-context evaluations with prospectively specified interventions
are needed to determine which forms of behavioral fidelity persist across
domains and simulator families.

\section{Conclusion}

We stress-tested an LLM persona simulator that appears well calibrated in a
single cold-start advertising scenario by freezing its configuration and
evaluating temporal transfer, product transfer, behavioral-prior sensitivity,
prompt paraphrases, and model substitution. The resulting picture is
asymmetric: calibration remains comparatively stable across time within the
original product, but does not transfer reliably across product contexts, and
the simulated population is sensitive to behavioral cues, prompt realization,
and model choice. These findings argue for evaluating LLM personas as
context-dependent behavioral simulators rather than assuming validity from
single-scenario agreement. Reliable persona simulation therefore requires
evidence across multiple held-out contexts and robustness dimensions, not
accuracy in one setting alone.

\bibliographystyle{plainnat}
\bibliography{socialagent_references}

\newpage
\appendix

\section{Evaluation scenarios and campaign statistics}
\label{app:scenario_stats}

Table~\ref{tab:scenario_stats} summarizes the development and held-out campaign settings used in the main evaluation.

\begin{table}[h!]
\caption{Development and held-out evaluation scenarios.}
\label{tab:scenario_stats}
\centering
\small
\begin{tabular}{lllrr}
\toprule
Scenario & Product & Period & Impressions & Clicks \\
\midrule
Product-01 Dev. & Jelly & Apr. 5--11 & 974,423 & 3,578 \\
Product-01 Temp. & Jelly & Aug. 12--18 & 1,193,688 & 4,301 \\
Product-02 & Baby food & Aug. 12--18 & 753,251 & 3,168 \\
Product-03 & Popcorn & Aug. 12--18 & 909,297 & 2,621 \\
\bottomrule
\end{tabular}
\end{table}

\section{Simulator and generation settings}
\label{app:model_settings}

Table~\ref{tab:model_settings} summarizes the model and generation settings used in the persona simulations. The primary simulator uses GPT-5-nano, while the cross-model stress test replaces it with Gemini 2.5 Flash-Lite while preserving the persona information, behavioral cue, advertisement inputs, and binary click-decision task.

\begin{table*}[h!]
\caption{Model and generation settings used in the primary and cross-model simulations.}
\label{tab:model_settings}
\centering
\small
\begin{tabularx}{\textwidth}{lXX}
\toprule
Setting & Primary simulator & Cross-model test \\
\midrule
Model
& \texttt{gpt-5-nano-2025-08-07}
& \texttt{gemini-2.5-flash-lite} \\

Temperature
& 1
& 1 \\

Reasoning/thinking setting
& Reasoning effort: low
& Thinking budget: 512 \\

Output task
& Binary click decision
& Binary click decision \\

Persona information
& Fixed
& Same \\

Behavioral cue
& Fixed
& Same \\

Ad-input format
& Fixed
& Same \\

LLM response seed
& Not fixed
& Not fixed \\

Execution
& Hosted batch API
& Hosted batch API \\
\bottomrule
\end{tabularx}
\end{table*}

For each persona--day instance, the number of binary simulations equals the
observed number of impressions, i.e., $N_{s,t}=I_{s,t}$. Across the four main
evaluation scenarios, this corresponds to 974,423 simulations for Product-01
Development, 1,193,688 for Product-01 Temporal held-out, 753,251 for
Product-02, and 909,297 for Product-03. Each reported main held-out scenario
is based on a single simulation run.

No random seed was fixed for LLM response generation; seed control was used
only during persona-data generation. All reported LLM simulations were
performed through hosted batch APIs. Because batch requests are scheduled by
the providers and may be processed asynchronously within their service window,
provider-side hardware information and a meaningful per-experiment wall-clock
runtime are not available.

The cross-model experiment is intended to assess model dependence rather than to optimize the Gemini configuration for the target campaigns. Accordingly, no product-specific calibration target or explicit CTR prior is introduced. Both models used the same prompt text and binary click-decision format, but differed in structured-output interfaces, reasoning settings, and image delivery methods. Failed responses (131 for GPT-5-nano and 30 for Gemini) contributed no clicks, while all impressions remained in the CTR denominator. The original model responses were not retained, limiting further analysis of the observed calibration difference. Across all reported main evaluations, stress tests, and diagnostics, the experiments issued approximately 20,914,391 individual LLM requests.

\section{Prompt variants for the paraphrase stress test}
\label{app:prompt_variants}

To evaluate sensitivity to prompt realization, we construct six formulations of the same directional behavioral prior. All variants express the same underlying claim that younger adults exhibit greater banner blindness than older adults, while varying lexical choice, modality, and statement strength. The six variants are:

\begin{enumerate}
    \item \textbf{Variant 1:}
    Younger adults may well demonstrate a much stronger tendency toward banner blindness than older adults.

    \item \textbf{Variant 2:}
    Younger adults are likely to ignore banner advertisements at a higher rate than older adults.

    \item \textbf{Variant 3:}
    Younger adults tend to show much stronger banner blindness than older adults.

    \item \textbf{Variant 4:}
    Younger adults clearly demonstrate a much stronger tendency toward banner blindness than older adults.

    \item \textbf{Variant 5:}
    Younger adults exhibit significantly more ``Banner Blindness'' than older adults.

    \item \textbf{Variant 6:}
    Younger adults consistently ignore banner advertisements at a substantially higher rate than older adults.
\end{enumerate}

Variant 3 corresponds to the behavioral cue used in the frozen simulator configuration. In the paraphrase stress test, the persona definition, advertisement input, model settings, and simulation procedure are held fixed while only the wording of the behavioral cue is changed.

We additionally evaluate three independently generated variants on Product-01 Development. Variants 7 and 8 are the first two of five paraphrases generated in a single call to Gemini 3.1 Pro Preview (temperature 0.7). Variant 9 is generated through English--Korean--English back-translation using Google Translate. All three variants use the same simulation settings as the original stress test.

\begin{enumerate}
\setcounter{enumi}{6}
\item \textbf{Variant 7 (LLM-generated):}
Banner blindness is significantly more prevalent among younger adults than older ones.

\item \textbf{Variant 8 (LLM-generated):}
Compared to older individuals, younger adults typically demonstrate a much higher level of banner blindness.

\item \textbf{Variant 9 (Back-translated):}
Younger adults tend to have a much stronger tendency to have lower cognitive ability regarding banners than older adults.
\end{enumerate}

\begin{table}[t]
\caption{Results for independently generated cue variants on Product-01 Development.}
\label{tab:independent_paraphrases}
\centering
\small
\begin{tabular}{lrrrr}
\toprule
Variant & MAE $\downarrow$ & MAPE (\%) $\downarrow$ & RMSE $\downarrow$ & CTR (\%) \\
\midrule
7 (LLM) & 39.6 & 60.8 & 50.5 & 0.492 \\
8 (LLM) & 68.1 & 57.6 & 87.3 & 0.123 \\
9 (Back-translated) & 89.4 & 84.7 & 103.2 & 0.224 \\
\bottomrule
\end{tabular}
\end{table}

The back-translation changes the meaning of ``banner blindness'' to ``lower cognitive ability regarding banners.'' We therefore distinguish Variant 9 from the meaning-preserving paraphrases.

\section{Full baseline results}
\label{app:full_baselines}

Table~\ref{tab:full_baseline_results} reports the complete set of non-LLM baselines used in the aggregate evaluation. The main paper reports two representative baselines---the rule-based average and the Direct Prior (0.2\%)---because each is the strongest non-LLM method in at least one evaluation scenario. Here, we additionally report the weighted rule-based baseline and Direct Prior variants using 0.5\% and 1.0\% CTR priors. We also include a persistence reference based on observed April persona-level CTRs, which differs from the cold-start baselines by using historical campaign outcomes.

\begin{table*}[t]
\caption{Full aggregate click-estimation results across the development and held-out scenarios. Lower values are better. Bold indicates the best result within each scenario.}
\label{tab:full_baseline_results}
\centering
\small
\begin{tabular}{llrrr}
\toprule
Scenario & Method & MAE $\downarrow$ & MAPE (\%) $\downarrow$ & RMSE $\downarrow$ \\
\midrule

\multirow{6}{*}{\shortstack[l]{Product-01\\Development}}
& Rule-based (avg) & 54.5 & 81.7 & 63.8 \\
& Rule-based (weighted avg) & 57.5 & 85.9 & 58.3 \\
& Direct Prior (0.2\%) & 51.1 & 37.1 & 73.0 \\
& Direct Prior (0.5\%) & 66.4 & 93.5 & 75.5 \\
& Direct Prior (1.0\%) & 176.2 & 252.0 & 198.0 \\
& Ours & \textbf{24.1} & \textbf{25.8} & \textbf{29.8} \\
\midrule

\multirow{7}{*}{\shortstack[l]{Product-01\\Temporal held-out}}
& Rule-based (avg) & 65.8 & 78.0 & 98.1 \\
& Rule-based (weighted avg) & 68.7 & 81.5 & 101.9 \\
& Direct Prior (0.2\%) & 73.5 & 54.4 & 87.0 \\
& Direct Prior (0.5\%) & 87.7 & 94.6 & 116.3 \\
& Direct Prior (1.0\%) & 218.1 & 244.9 & 281.2 \\
& Persistence (April CTR) & \textbf{25.2} & \textbf{25.9} & \textbf{32.2} \\
& Ours & 31.2 & 27.9 & 36.8 \\
\midrule

\multirow{6}{*}{\shortstack[l]{Product-02\\Product held-out}}
& Rule-based (avg) & \textbf{25.1} & \textbf{30.2} & \textbf{33.5} \\
& Rule-based (weighted avg) & 27.3 & 32.8 & 36.1 \\
& Direct Prior (0.2\%) & 48.0 & 52.1 & 51.5 \\
& Direct Prior (0.5\%) & 35.4 & 41.0 & 43.3 \\
& Direct Prior (1.0\%) & 124.8 & 143.5 & 147.1 \\
& Ours & 401.5 & 461.0 & 479.4 \\
\midrule

\multirow{6}{*}{\shortstack[l]{Product-03\\Product held-out}}
& Rule-based (avg) & 62.9 & 113.3 & 70.7 \\
& Rule-based (weighted avg) & 66.5 & 119.0 & 74.1 \\
& Direct Prior (0.2\%) & \textbf{33.5} & \textbf{43.5} & \textbf{39.0} \\
& Direct Prior (0.5\%) & 58.3 & 104.0 & 74.9 \\
& Direct Prior (1.0\%) & 184.9 & 301.6 & 208.8 \\
& Ours & 60.9 & 77.8 & 68.5 \\
\bottomrule
\end{tabular}
\end{table*}

The full comparison reinforces the pattern reported in the main text. The frozen simulator remains the strongest tested method on Product-01 Development and outperforms the cold-start baselines in the temporal held-out setting, while the persistence reference achieves lower temporal prediction errors. Under the product shifts, however, this advantage does not persist: Product-02 is substantially better predicted by both rule-based baselines and all tested direct-prior settings, while Product-03 is best predicted by the simple 0.2\% direct prior.

\section{Post-hoc contextual diagnostic}
\label{app:posthoc_diagnostic}

After observing the held-out performance degradation on Product-03, we inspect the model-generated reasoning for recurring explanations that could account for the failure. This analysis identifies repeated references to travel-related contextual information in the advertisement caption.

We therefore conduct a single post-hoc diagnostic in which the travel-related caption terms are removed while the remaining persona, behavioral cue, advertisement representation, model settings, and simulation procedure are kept unchanged. This intervention is performed only after inspecting the original Product-03 held-out results and is therefore not treated as part of the frozen held-out evaluation or as evidence of prospective generalization. Its purpose is solely to examine whether the identified contextual information contributes to the observed simulation behavior.

\section{Broader impacts}

More reliable validation of LLM personas may reduce the risk of treating
scenario-specific agreement as evidence of general behavioral validity.
At the same time, demographic persona simulation could reinforce stereotypes
or support inappropriate targeting if simulated behavior is treated as a
substitute for observed human behavior. Miscalibrated simulators may also
lead to incorrect conclusions about population preferences or responses.
Our results therefore support the use of held-out and robustness evaluation
before persona simulations are used for behavioral or decision-making
applications.

\newpage
\section*{NeurIPS Paper Checklist}

\begin{enumerate}

\item {\bf Claims}
    \item[] Question: Do the main claims made in the abstract and introduction accurately reflect the paper's contributions and scope?
    \item[] Answer: \answerYes{} %
    \item[] Justification: The abstract and introduction state the scope of the frozen temporal and product held-out evaluations and the robustness analyses. The claims are supported by Sections 4--6 and are explicitly limited to the evaluated settings.
    
\item {\bf Limitations}
    \item[] Question: Does the paper discuss the limitations of the work performed by the authors?
    \item[] Answer: \answerYes{} %
    \item[] Justification: Section 6 discusses limitations in the number of products, personas, temporal periods, prompt interventions, and simulator models, and distinguishes the post-hoc Product-03 diagnostic from prospective evidence.
    
\item {\bf Theory assumptions and proofs}
    \item[] Question: For each theoretical result, does the paper provide the full set of assumptions and a complete (and correct) proof?
    \item[] Answer: \answerNA{} %
    \item[] Justification: The paper does not present theoretical results, theorems, or formal proofs.
    
\item {\bf Experimental result reproducibility}
    \item[] Question: Does the paper fully disclose all the information needed to reproduce the main experimental results of the paper to the extent that it affects the main claims and/or conclusions of the paper (regardless of whether the code and data are provided or not)?
    \item[] Answer: \answerYes{}
    \item[] Justification: Sections 3--5 specify the persona definitions, behavioral cue, simulation procedure, frozen held-out protocol, evaluation metrics, and robustness interventions. The appendix provides exact model and generation settings, simulation volumes, prompt variants, campaign statistics, and complete baseline results.
    
\item {\bf Open access to data and code}
    \item[] Question: Does the paper provide open access to the data and code, with sufficient instructions to faithfully reproduce the main experimental results, as described in supplemental material?
    \item[] Answer: \answerNo{} %
    \item[] Justification: The underlying advertising data and implementation code are not publicly released at submission time. The paper and appendix provide aggregate campaign statistics, prompt formulations, model configurations, and evaluation procedures.
    
\item {\bf Experimental setting/details}
    \item[] Question: Does the paper specify all the training and test details (e.g., data splits, hyperparameters, how they were chosen, type of optimizer) necessary to understand the results?
    \item[] Answer: \answerYes{}
    \item[] Justification: Sections 3.2--3.5 describe the development configuration, frozen temporal and product held-out evaluations, stress tests, and evaluation metrics. Appendix B reports the exact simulator versions, generation parameters, simulation volumes, seeding policy, and execution procedure.
    
\item {\bf Experiment statistical significance}
    \item[] Question: Does the paper report error bars suitably and correctly defined or other appropriate information about the statistical significance of the experiments?
    \item[] Answer: \answerNo{} %
    \item[] Justification: The frozen held-out and stress-test experiments are reported as point estimates; we do not report repeated-run uncertainty intervals or formal statistical significance tests for these evaluations.
    
\item {\bf Experiments compute resources}
    \item[] Question: For each experiment, does the paper provide sufficient information on the computer resources (type of compute workers, memory, time of execution) needed to reproduce the experiments?
    \item[] Answer: \answerNo{} %
    \item[] Justification: The experiments were executed through hosted batch APIs, and Appendix B reports the simulation/request volumes and execution mode. However, provider-side compute hardware, memory, and meaningful per-experiment wall-clock runtime are not exposed because batch jobs are scheduled asynchronously by the API providers.
    
\item {\bf Code of ethics}
    \item[] Question: Does the research conducted in the paper conform, in every respect, with the NeurIPS Code of Ethics \url{https://neurips.cc/public/EthicsGuidelines}?
    \item[] Answer: \answerYes{} %
    \item[] Justification: The authors reviewed the NeurIPS Code of Ethics and conducted the study in accordance with it. Data-use and human-subjects considerations are addressed in the corresponding checklist items.
    
\item {\bf Broader impacts}
    \item[] Question: Does the paper discuss both potential positive societal impacts and negative societal impacts of the work performed?
    \item[] Answer: \answerYes{}
    \item[] Justification: The Broader Impacts section discusses the potential benefit of more reliable behavioral validation as well as risks from demographic stereotyping, inappropriate targeting, and decisions based on miscalibrated simulated behavior.    

\item {\bf Safeguards}
    \item[] Question: Does the paper describe safeguards that have been put in place for responsible release of data or models that have a high risk for misuse (e.g., pre-trained language models, image generators, or scraped datasets)?
    \item[] Answer: \answerNA{} %
    \item[] Justification: The paper does not release a new pretrained model or a high-risk dataset requiring release safeguards.
    
\item {\bf Licenses for existing assets}
    \item[] Question: Are the creators or original owners of assets (e.g., code, data, models), used in the paper, properly credited and are the license and terms of use explicitly mentioned and properly respected?
    \item[] Answer: \answerNo{}
    \item[] Justification: The study uses commercially available hosted LLM services and proprietary advertising campaign data under their applicable access conditions, but the paper does not enumerate the specific licenses or terms of use for these existing assets. No third-party dataset, model, or code asset is redistributed as part of this work.
    
\item {\bf New assets}
    \item[] Question: Are new assets introduced in the paper well documented and is the documentation provided alongside the assets?
    \item[] Answer: \answerNA{} %
    \item[] Justification: The paper does not introduce or release a new dataset, model, or other research asset.
    
\item {\bf Crowdsourcing and research with human subjects}
    \item[] Question: For crowdsourcing experiments and research with human subjects, does the paper include the full text of instructions given to participants and screenshots, if applicable, as well as details about compensation (if any)? 
    \item[] Answer: \answerNA{}
    \item[] Justification: The study does not recruit participants, conduct crowdsourcing, or administer research interventions to users. It analyzes historical, de-identified aggregate advertising outcomes collected during ordinary campaign operation.
    
\item {\bf Institutional review board (IRB) approvals or equivalent for research with human subjects}
    \item[] Question: Does the paper describe potential risks incurred by study participants, whether such risks were disclosed to the subjects, and whether Institutional Review Board (IRB) approvals (or an equivalent approval/review based on the requirements of your country or institution) were obtained?
    \item[] Answer: \answerNA{}
    \item[] Justification: The study does not involve recruited research participants or experimental interventions with human subjects. The analysis is based on historical, de-identified aggregate advertising outcomes, so participant-risk and IRB reporting requirements addressed by this checklist item are not applicable.
    
\item {\bf Declaration of LLM usage}
    \item[] Question: Does the paper describe the usage of LLMs if it is an important, original, or non-standard component of the core methods in this research? Note that if the LLM is used only for writing, editing, or formatting purposes and does \emph{not} impact the core methodology, scientific rigor, or originality of the research, declaration is not required.
    \item[] Answer: \answerYes{} %
    \item[] Justification: LLMs are a core component of the methodology. Sections 3.1--3.4 describe the persona-simulation procedure, behavioral-cue interventions, prompt paraphrases, and cross-model evaluation; model settings are provided in Appendix B.
    
\end{enumerate}

\end{document}